\documentclass[conference]{IEEEtran}
\usepackage[T1]{fontenc}
\usepackage[utf8]{inputenc}
\usepackage{cite}
\usepackage{amsmath,amssymb}
\usepackage{graphicx}
\usepackage{booktabs}
\usepackage{xcolor}
\usepackage{url}
\usepackage[hidelinks]{hyperref}

\begin{document}

\title{A Controlled Benchmark of NeuralSound and Moises for Two-Stem Music Source Separation}

\author{
\IEEEauthorblockN{Anik Ekka and Tashin Ahamed}
\IEEEauthorblockA{
NeuralSound LLC\\
\href{https://neuralsound.org}{www.neuralsound.org}\\
\texttt{support@neuralsound.org}
}
}

\maketitle

\begin{abstract}
Commercial music source-separation services are widely used for vocal isolation and instrumental extraction, yet standardized evaluations of their performance remain limited. This study presents a developer-conducted comparison of NeuralSound and Moises using all 50 recordings from the MUSDB18-HQ test set in a two-stem vocals/accompaniment setting. Both services processed identical, unmodified mixtures, and their outputs were evaluated using SI-SDR, SI-SIR, SI-SAR, BSS Eval v4, global SDR, spectral distances, and CLAP-based Fr\'echet Audio Distance (FAD). Statistical comparisons employed paired Wilcoxon signed-rank tests with Holm correction and bootstrap confidence intervals. NeuralSound achieved higher scores on most objective metrics, with median paired SI-SDR improvements of $0.51$~dB for vocals (95\% CI: $[0.31,0.67]$; 39/50 tracks) and $0.96$~dB for accompaniment (95\% CI: $[0.70,1.31]$; 43/50 tracks). BSS Eval SDR and CLAP-FAD also favoured NeuralSound on both stems. However, A-weighted mel-spectral distance and residual levels during vocal-free passages showed no significant differences, while Moises performed better on individual tracks by up to $6.4$~dB in vocal SI-SDR. Overall, NeuralSound demonstrated a modest but consistent objective advantage under the tested conditions, although perceptual superiority remains unverified.

\par\noindent
\textcolor{red}{\textbf{Disclosure:} This comparison was conducted by NeuralSound, which has a commercial interest in the results. Independent verification is encouraged, and NeuralSound offers free testing credits to researchers and evaluators upon request at \texttt{support@neuralsound.org}.}
\end{abstract}

\begin{center}
\textcolor{blue}{\href{https://github.com/neuralsound407/Benchmark-of-NeuralSound-and-Moises-}{\textbf{Code and Evaluation Results Available on GitHub}}}
\end{center}


\section{Introduction}
Music source separation (MSS) aims to recover constituent sources from a recorded mixture, enabling tasks such as karaoke production, remixing, musical practice, and audio post-production~\cite{cano2019introduction,rafii2018overview}. In the two-stem formulation, the objective is to estimate vocals and the complementary accompaniment. Publicly available datasets and evaluation campaigns have enabled increasingly systematic comparisons of research methods~\cite{rafii2017musdb18,stoter2018sisec,mitsufuji2022mdx,fabbro2024sdx}. In particular, MUSDB18 and its uncompressed release MUSDB18-HQ provide widely used music mixtures and isolated source references~\cite{rafii2019musdb18hq}.

The same degree of transparency is often unavailable for commercial, cloud-hosted separation services. Their internal architectures, training sets, preprocessing chains, and deployed model versions may not be disclosed or independently controllable. Consequently, the measurable object in such a study is the \emph{service output} under a documented workflow, rather than an isolated neural-network architecture. This distinction also matters when interpreting performance differences: two services may provide the same semantic target while employing different processing and export pipelines.

We compare the NeuralSound music-separation web service, developed by NeuralSound LLC~\cite{neuralsound}, with the Moises web service~\cite{moises} on all 50 MUSDB18-HQ test songs using identical mixtures and a common objective evaluation pipeline. The study addresses five research questions: (RQ1) Which service yields higher vocal reconstruction fidelity? (RQ2) Which performs better for accompaniment? (RQ3) What do interference- and artifact-related measures reveal about the error profiles? (RQ4) How consistent are the differences across songs, and how robust are they statistically? (RQ5) Do conclusions agree across signal-based, spectral, and embedding-based metrics?

The contributions are a complete-test-split comparison of two deployed services, paired track-level reporting across complementary metric families, and a detailed examination of discordant metrics, exceptional songs, and threats to validity. Because the evaluation was performed by authors affiliated with NeuralSound, the work is presented explicitly as an \emph{author-conducted comparative benchmark}, with the relationship disclosed in the Conflict of Interest section.

\section{Related Work}

\subsection{Music Source Separation and Benchmark Development}

Music source separation (MSS) has evolved from conventional signal-processing techniques to deep learning-based systems capable of extracting vocals and individual instruments from complex mixtures. Rafii \emph{et al.}~\cite{rafii2018overview} reviewed foundational approaches to singing voice and accompaniment separation, while Cano \emph{et al.}~\cite{cano2019introduction} provided a broader survey of MSS methods, challenges, and applications.

The introduction of MUSDB18~\cite{rafii2017musdb18} and the SiSEC 2018 evaluation campaign~\cite{stoter2018sisec} established widely adopted benchmarks for comparing separation algorithms under common conditions. MUSDB18-HQ~\cite{rafii2019musdb18hq} subsequently provided uncompressed, full-bandwidth recordings, eliminating the lossy audio encoding present in the original distribution. More recent competitions, including MDX'21~\cite{mitsufuji2022mdx} and SDX'23~\cite{fabbro2024sdx}, further advanced standardized evaluation and highlighted continuing progress in separation performance.

Modern architectures such as Open-Unmix~\cite{stoter2019openunmix}, Hybrid Transformer Demucs~\cite{rouard2023htdemucs}, and band-split recurrent neural networks~\cite{luo2023bsrnn} demonstrate the effectiveness of deep learning for music demixing. However, published model-level results are not necessarily comparable with those of deployed commercial services because of differences in training data, separation configurations, preprocessing, and evaluation protocols. These considerations motivate evaluating commercial systems directly under matched input and scoring conditions.

\subsection{Objective Evaluation and Perceptual Quality}

Reliable evaluation of source separation requires measuring both target reconstruction and unwanted interference. The BSS Eval framework introduced signal-to-distortion (SDR), signal-to-interference (SIR), and signal-to-artifacts (SAR) ratios~\cite{vincent2006bsseval}. Its subsequent implementations, including BSS Eval v4 and \texttt{museval}, have been widely adopted in MUSDB18-based evaluations~\cite{stoter2018sisec,musevalsoftware}. Le Roux \emph{et al.}~\cite{leroux2019sdr} examined ambiguities in conventional SDR definitions and emphasized scale-invariant SDR (SI-SDR) as a more clearly defined reconstruction metric. Whole-track SDR has also been employed in music-demixing challenges~\cite{mitsufuji2022mdx,fabbro2024sdx}.

Nevertheless, objective reconstruction accuracy does not necessarily correspond to perceived audio quality. Emiya \emph{et al.}~\cite{emiya2011peass} investigated perceptually motivated evaluation of separated sources, while Torcoli \emph{et al.}~\cite{torcoli2021objective} demonstrated that the relationship between objective metrics and listening judgments depends on the application domain.

More recently, Jaffe and Burgoyne~\cite{jaffe2025bakeoff} compared objective separation metrics against human listening evaluations, finding that metric effectiveness varies across source types. SDR was particularly informative for vocals, whereas SI-SAR showed stronger relationships with listener ratings for drums and bass. Fr\'echet Audio Distance (FAD)~\cite{kilgour2019fad} provides a complementary distribution-based measure of audio similarity, although its interpretation depends on the embedding model and evaluation dataset~\cite{gui2024fadtk,wu2023clap}.

\subsection{Research Gap and Study Positioning}

While existing research extensively evaluates separation architectures and benchmark performance, directly comparable assessments of deployed commercial services remain limited. Such evaluations are complicated by proprietary model architectures, undisclosed training datasets, and service-specific processing pipelines.

To address this gap, NeuralSound conducts a controlled, developer-led comparison against Moises using the complete 50-song MUSDB18-HQ test partition. Unlike architecture-focused studies, this work evaluates the audio outputs delivered by the two services under documented operating conditions. By combining signal-based, spectral, and embedding-based metrics with paired statistical analysis, the study aims to provide a transparent and reproducible assessment of their relative performance. Given NeuralSound's commercial involvement, the findings are presented with explicit disclosure and an invitation for independent verification.

\section{Systems and Data}
\subsection{Dataset and reference construction}
We evaluate the entire 50-song MUSDB18-HQ test split~\cite{rafii2019musdb18hq}. The recordings are provided as uncompressed, 44.1-kHz stereo WAV files. For each song, the vocal reference is the supplied \texttt{vocals.wav}; the accompaniment reference is constructed by summing the \texttt{drums}, \texttt{bass}, and \texttt{other} stems. Each web service received the dataset's original \texttt{mixture.wav} with no signal-level modifications; only filenames were changed, to \texttt{mixture\_tNN.wav}, for tracking. The analysis concerns full-track, two-stem output and does not evaluate the accuracy of individual instrumental stems.

\subsection{Service configurations and acquisition}
Both systems were accessed in Chrome through paid web accounts on 21 November 2026. The following user-facing configurations were recorded:
\begin{itemize}
\item \textbf{NeuralSound}~\cite{neuralsound}: \emph{Music Separation} $\rightarrow$ \emph{Vocal, Instrumental} (two tracks); WAV export, 44.1~kHz stereo, 24-bit PCM.
\item \textbf{Moises}~\cite{moises} (Premium): \emph{Separate Stems} $\rightarrow$ \emph{Vocals only}, producing \emph{Vocals} and \emph{Other}; WAV export, 44.1~kHz stereo, 24-bit PCM. The upload initially triggered the service's default four-stem process; a vocals-only separation was then explicitly requested before export.
\end{itemize}
The configurations target the same two semantic sources, but they do not imply that internal model settings or export resolution were matched. No downloaded waveform was manually enhanced, denoised, or edited. One NeuralSound task was resubmitted because a web-session logout prevented initiation. One Moises export was repeated and yielded a byte-identical file. Two additional Moises files were renamed without modifying their contents, as confirmed by unchanged checksums. The experiment covers 100 successful service--song evaluations (50 songs per service), each yielding two stems; administrative events and settings were recorded in \texttt{run\_log.csv}.

\section{Evaluation Method}
\subsection{Temporal alignment}
For each service--song pair, the sum of the two estimated stems was cross-correlated with the input mixture to detect a constant delay within $\pm1$~s. Estimates would be shifted and trimmed or zero-padded to the reference duration where necessary. The recorded analysis detected a zero-sample delay for all 100 service--song pairs. Evaluation otherwise used the original exported waveforms, apart from the resampling and mono conversion required by the FAD embedding pipeline.

\subsection{Signal-based and spectral metrics}
Let $s$ denote a reference source and $\hat{s}$ its estimate, with both stereo channels concatenated for the principal waveform-level analysis. Defining $\alpha=\langle\hat{s},s\rangle/\|s\|_2^2$, the scale-invariant signal-to-distortion ratio is~\cite{leroux2019sdr}
\begin{equation}
\mathrm{SI\text{-}SDR}=10\log_{10}\left(\frac{\|\alpha s\|_2^2}{\|\hat{s}-\alpha s\|_2^2}\right).
\end{equation}
SI-SIR and SI-SAR follow the adopted scale-invariant reference-projection decomposition; implementation details are retained in the evaluation code. We also compute BSS Eval v4 SDR, SIR, and SAR with \texttt{museval} (1-s windows, followed by within-song median aggregation)~\cite{vincent2006bsseval,stoter2018sisec}; whole-track SDR defined as
\begin{equation}
\mathrm{SDR}_{\mathrm{global}}=10\log_{10}\left(\frac{\|s\|_2^2}{\|s-\hat{s}\|_2^2}\right),
\end{equation}
following the broad form used in music-demixing challenges~\cite{mitsufuji2022mdx,fabbro2024sdx}; and a 1-s-window median SI-SDR. The unprocessed mixture serves as a baseline estimate for each target.

An independent calculation using \texttt{nussl}~\cite{manilow2018nussl} provides cross-checks of the scale-invariant metrics and additional SD-SDR, SNR, and per-channel outputs. Spectral measures are obtained with \texttt{auraloss}~\cite{steinmetz2020auraloss}, including multi-resolution STFT losses~\cite{yamamoto2020pwg} and an A-weighted, mel-scaled configuration (FFT sizes 1024, 2048, and 8192; 128 mel bands). These spectral distances are reported as complementary measures, rather than assumed direct proxies for hearing.

\subsection{Embedding and diagnostic measures}
We calculate Fr\'echet Audio Distance (FAD)~\cite{kilgour2019fad} using \texttt{fadtk}~\cite{gui2024fadtk} with the LAION-CLAP music embedding model~\cite{wu2023clap}. The specified pipeline converts signals to 48-kHz mono audio and uses 10-s windows with a 1-s hop. FAD is evaluated at two levels: (i) separately within each song, between the estimated and corresponding reference windows, and (ii) corpus-wide, between embeddings from all 50 estimates and all 50 references. Because heavily overlapping windows are not independent observations, and per-song covariance estimates may be noisy, FAD is interpreted with caution.

Two further checks are reported. The \emph{target-silent residual} measures normalized output energy in 1-s frames whose target-reference energy falls below $-60$~dB relative to mean mixture-frame energy. \emph{Mixture inconsistency} measures the mismatch between the input and the sum of the two delivered stems:
\begin{equation}
E_{\mathrm{mix}}=10\log_{10}\frac{\|x-\hat{s}_{v}-\hat{s}_{a}\|_2^2}{\|x\|_2^2},
\end{equation}
where $x$ is the mixture. A lower $E_{\mathrm{mix}}$ denotes better reconstruction of the mixture by the combined outputs; it does not, by itself, establish more accurate separation of either individual stem.

\subsection{Paired statistical analysis}
The primary experimental unit is the \emph{song}, not an overlapping segment. For each metric and target, we report the median of song-wise paired differences (NeuralSound minus Moises), a 95\% percentile-bootstrap interval with 10\,000 song resamples~\cite{efron1993bootstrap}, and a two-sided Wilcoxon signed-rank test~\cite{wilcoxon1945} implemented in SciPy~\cite{virtanen2020scipy}. The reported analysis uses Holm-adjusted $p$-values~\cite{holm1979}. The correction family comprises two targets for each primary metric, while the supplementary family comprises the 19 comparisons in Table~\ref{tab:extra}; consequently, these adjusted values do \emph{not} represent a single familywise correction over every reported metric. We describe a difference as statistically supported only if the percentile interval excludes zero and the adjusted $p$-value is below 0.05. Corpus-level FAD uses a paired bootstrap over 50 songs with 1\,000 resamples. Song-level comparisons and uncertainty intervals should not be confused with sample-level or window-level precision.

\section{Results}
\begin{table*}[t]
\centering
\caption{Primary metrics on the 50 MUSDB18-HQ test songs: median [interquartile range] over songs, in dB (higher is better). ``Mixture'' is the unprocessed input used as the estimate for both stems. Values marked $^{\dagger}$ use $n=49$ (BSSEval returned NaN for one song).}
\label{tab:medians}
\setlength{\tabcolsep}{4pt}
\begin{tabular}{lcccccc}
\toprule
 & \multicolumn{3}{c}{Vocals} & \multicolumn{3}{c}{Accompaniment} \\
\cmidrule(lr){2-4}\cmidrule(lr){5-7}
Metric & NeuralSound & Moises & Mixture & NeuralSound & Moises & Mixture \\
\midrule
SI-SDR & 12.51 [9.38, 14.33] & 11.81 [8.82, 13.70] & $-$5.73 [$-$8.52, $-$3.95] & 18.37 [15.80, 19.95] & 17.66 [15.16, 18.80] & 5.72 [3.96, 8.52] \\
SI-SIR & 33.04 [27.93, 37.65] & 31.39 [26.94, 35.42] & $-$5.73 [$-$8.52, $-$3.95] & 31.72 [28.17, 36.82] & 31.75 [27.64, 35.55] & 5.72 [3.96, 8.55] \\
SI-SAR & 12.55 [9.42, 14.39] & 11.87 [8.87, 13.79] & 61.55 [59.29, 63.17] & 18.85 [16.23, 20.05] & 17.94 [15.66, 18.91] & 67.28 [66.26, 68.78] \\
Global SDR & 12.75 [9.85, 14.49] & 12.07 [9.35, 13.89] & $-$5.73 [$-$8.54, $-$3.96] & 18.44 [15.90, 19.99] & 17.73 [15.29, 18.86] & 5.73 [3.96, 8.54] \\
BSSEval SDR & 12.59 [9.81, 14.89] & 11.67 [8.64, 14.24] & $-$5.25 [$-$7.72, $-$3.58] & 18.50 [15.71, 20.52] & 17.34 [15.12, 19.41] & 5.26 [3.58, 7.72] \\
BSSEval SIR & 27.95 [23.07, 31.05] & 25.76 [21.21, 29.07]$^{\dagger}$ & $-$5.25 [$-$7.51, $-$3.42] & 27.64 [23.67, 30.95] & 28.08 [24.46, 31.38] & 5.25 [3.57, 7.73] \\
BSSEval SAR & 12.51 [9.69, 14.93] & 11.63 [8.29, 14.06]$^{\dagger}$ & 67.89 [67.13, 69.12] & 19.01 [16.38, 20.45] & 17.57 [15.61, 19.66] & 67.89 [67.13, 69.12] \\
\bottomrule
\end{tabular}
\end{table*}

\begin{table}[t]
\centering
\caption{Paired comparison on the primary metrics. $\Delta$ is the median over songs of (NeuralSound $-$ Moises) in dB with a 95\% bootstrap CI; W/L counts songs on which NeuralSound/Moises scores higher; $p_\mathrm{H}$ is the Wilcoxon signed-rank $p$-value after Holm correction (per metric, over the two stems).}
\label{tab:paired}
\setlength{\tabcolsep}{3pt}
\begin{tabular}{llcccc}
\toprule
Stem & Metric & $n$ & $\Delta$ [95\% CI] & W/L & $p_\mathrm{H}$ \\
\midrule
Voc. & SI-SDR & 50 & +0.51 [+0.31, +0.67] & 39/11 & 0.005 \\
Voc. & SI-SIR & 50 & +1.77 [+1.30, +2.06] & 43/7 & $<$0.001 \\
Voc. & SI-SAR & 50 & +0.48 [+0.30, +0.65] & 39/11 & 0.006 \\
Voc. & Global SDR & 50 & +0.45 [+0.29, +0.64] & 39/11 & 0.004 \\
Voc. & BSSEval SDR & 50 & +1.03 [+0.73, +1.14] & 44/6 & $<$0.001 \\
Voc. & BSSEval SIR & 49 & +1.62 [+1.33, +1.85] & 44/5 & $<$0.001 \\
Voc. & BSSEval SAR & 49 & +0.90 [+0.73, +1.13] & 46/3 & $<$0.001 \\
Voc. & SI-SDR (1-s med.) & 50 & +0.71 [+0.59, +0.86] & 43/7 & $<$0.001 \\
\midrule
Acc. & SI-SDR & 50 & +0.96 [+0.70, +1.31] & 43/7 & $<$0.001 \\
Acc. & SI-SIR & 50 & +0.91 [+0.68, +1.33] & 37/13 & 0.013 \\
Acc. & SI-SAR & 50 & +1.02 [+0.77, +1.33] & 45/5 & $<$0.001 \\
Acc. & Global SDR & 50 & +0.92 [+0.67, +1.28] & 44/6 & $<$0.001 \\
Acc. & BSSEval SDR & 50 & +1.12 [+0.79, +1.27] & 46/4 & $<$0.001 \\
Acc. & BSSEval SIR & 50 & +0.32 [$-$0.19, +0.74] & 29/21 & 0.723 \\
Acc. & BSSEval SAR & 50 & +1.08 [+0.90, +1.33] & 49/1 & $<$0.001 \\
Acc. & SI-SDR (1-s med.) & 50 & +1.58 [+1.30, +1.99] & 48/2 & $<$0.001 \\
\bottomrule
\end{tabular}
\end{table}

\subsection{Evaluation Validation and Anomalies}

To verify the reliability of the evaluation, we compared separation outputs against the unprocessed-mixture baseline and independently validated the computed metrics. Both NeuralSound and Moises exceeded the baseline in 99 of 100 song--stem combinations, corresponding to 198 of 200 comparisons overall. The only shared failure occurred on the accompaniment of \emph{Little Chicago's Finest -- My Own}, where both services achieved lower SI-SDR than the original mixture.

Independent verification using \texttt{nussl} showed numerical agreement with the primary SI-SDR, SI-SIR, and SI-SAR calculations, with a maximum absolute discrepancy of $9.4\times10^{-7}$~dB. A documented dataset inconsistency affects \emph{PR -- Oh No}~\cite{sigsep_musdb_page}, while undefined BSS Eval SIR and SAR values for one Moises vocal estimate reduced the corresponding paired sample size to $n=49$. These cases were retained and documented to ensure transparent reporting of the evaluation results.

\subsection{Vocals and accompaniment (RQ1, RQ2, RQ4)}
\begin{figure*}[t]
\centering
\includegraphics[width=\textwidth]{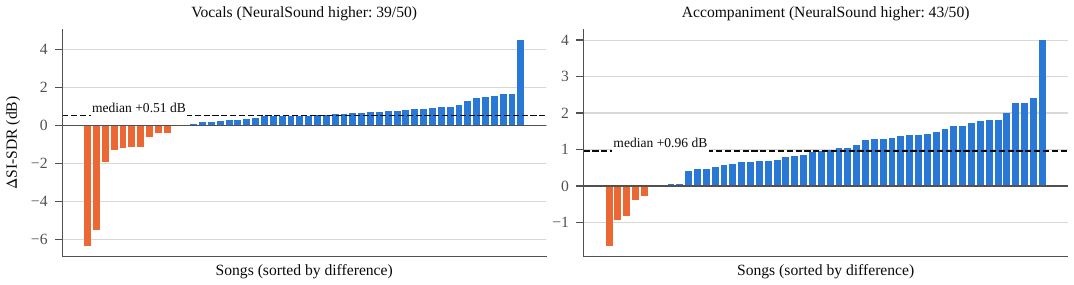}
\caption{Per-song SI-SDR difference (NeuralSound $-$ Moises), sorted. Blue: NeuralSound higher; orange: Moises higher. Dashed line: median difference.}
\label{fig:diff}
\end{figure*}

Table~\ref{tab:medians} gives medians and Table~\ref{tab:paired} the paired tests. On vocals, NeuralSound scores higher in median SI-SDR (12.51 vs.\ 11.81~dB), with a paired difference of $+0.51$~dB (95\% CI $[0.31, 0.67]$, higher on 39/50 songs, $p_\mathrm{H}=0.005$); with BSSEval SDR the difference is $+1.03$~dB ($[0.73, 1.14]$, 44/50). On accompaniment, the SI-SDR difference is $+0.96$~dB ($[0.70, 1.31]$, 43/50) and the BSSEval SDR difference $+1.12$~dB ($[0.79, 1.27]$, 46/50), both $p_\mathrm{H}<0.001$. All SDR-type metrics agree in direction (Fig.~\ref{fig:diff}). The practical audibility of these differences cannot be determined from SI-SDR alone~\cite{emiya2011peass,jaffe2025bakeoff}.

\begin{figure}[t]
\centering
\includegraphics[width=\columnwidth]{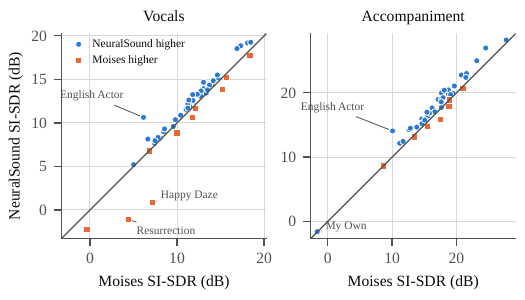}
\caption{Per-song SI-SDR of NeuralSound versus Moises. Points above the diagonal favour NeuralSound. Labelled songs are discussed in the text.}
\label{fig:scatter}
\end{figure}

Performance differences are not uniform (Figs.~\ref{fig:diff} and~\ref{fig:scatter}). Moises scores higher on vocals for 11 songs, most strongly on \emph{PR -- Happy Daze} (7.20 vs.\ 0.84~dB) and \emph{Skelpolu -- Resurrection} (4.41 vs.\ $-1.10$~dB), and on accompaniment for 7 songs. NeuralSound's largest margin is on \emph{James Elder \& Mark M Thompson -- The English Actor} (vocals 10.64 vs.\ 6.15~dB; accompaniment 14.07 vs.\ 10.07~dB). Excluding the two songs with data or shared-failure issues (\emph{PR -- Oh No}, \emph{My Own}) leaves the conclusions unchanged (SI-SDR $+0.51$/$+1.01$~dB for vocals/accompaniment, uncorrected $p\le0.0025$).

\subsection{Mean values}
\begin{figure*}[t]
\centering
\includegraphics[width=\textwidth]{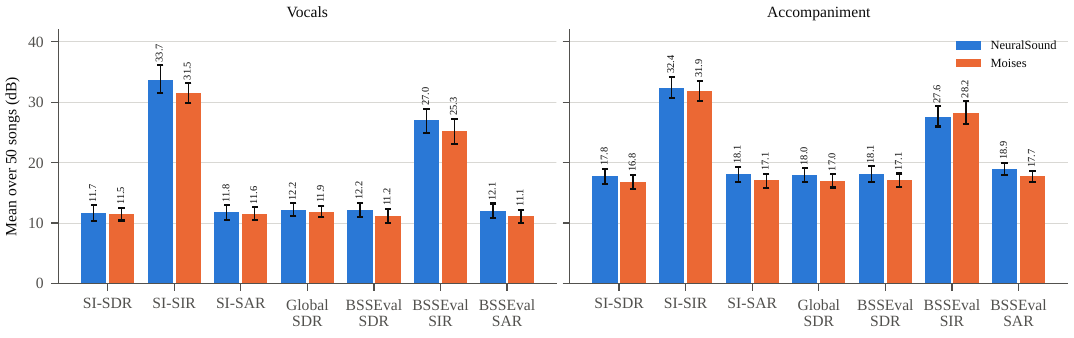}
\caption{Mean of each primary metric over the 50 songs (dB, higher is better), with 95\% bootstrap confidence intervals of the mean. BSSEval SIR/SAR for Moises vocals use $n=49$. Error bars are unpaired; see Table~\ref{tab:paired} for paired tests.}
\label{fig:means}
\end{figure*}

\begin{figure*}[t]
\centering
\includegraphics[width=\textwidth]{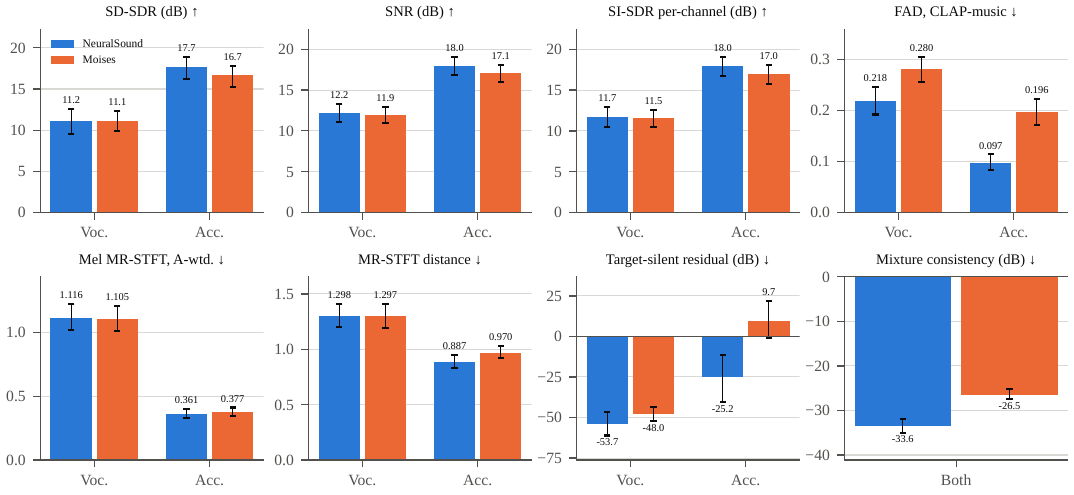}
\caption{Mean of each additional metric with 95\% bootstrap confidence intervals of the mean ($\uparrow$ higher is better, $\downarrow$ lower is better). Target-silent residual for accompaniment uses the 32 songs with a-cappella passages; mixture consistency is computed once per song from both stems. Paired tests are in Table~\ref{tab:extra}.}
\label{fig:meansextra}
\end{figure*}

Figs.~\ref{fig:means} and~\ref{fig:meansextra} show the mean of every metric with 95\% bootstrap confidence intervals of the mean (10\,000 resamples). The bars give a compact overview; the inferential statements in this paper rest on the paired, median-based analysis of Tables~\ref{tab:paired} and~\ref{tab:extra}. Error bars of the two systems are unpaired, so overlapping intervals do not imply that there is no paired difference. On means, NeuralSound is higher than Moises on every primary metric except accompaniment BSSEval SIR (27.62 vs.\ 28.20~dB). The mean vocal SI-SDR difference ($+0.22$~dB; 11.72 vs.\ 11.50~dB) is smaller than the median paired difference ($+0.51$~dB) because Moises' large wins on two songs (Fig.~\ref{fig:diff}) weigh more heavily in a mean. For accompaniment, the mean difference ($+0.96$~dB) matches the median. Among the additional metrics, the means favour NeuralSound on FAD (vocals 0.218 vs.\ 0.280; accompaniment 0.098 vs.\ 0.196) and mixture consistency ($-33.6$ vs.\ $-26.5$~dB). The mel-spectral distance is again essentially tied (vocals 1.116 vs.\ 1.105, nominally favouring Moises). Means of the target-silent residual are dominated by a few near-silent outputs whose level in dB is very low, so for that metric the median-based results of Table~\ref{tab:extra} should be preferred.

\subsection{Interference versus artifacts (RQ3)}
For vocals, the largest difference is in interference: SI-SIR $+1.77$~dB ($[1.30, 2.06]$, 43/50) against SI-SAR $+0.48$~dB ($[0.30, 0.65]$), i.e.\ NeuralSound's vocal estimates contain less accompaniment bleed, while artifact levels differ less. For accompaniment the pattern reverses: SI-SAR $+1.02$~dB ($[0.77, 1.33]$, 45/50) against SI-SIR $+0.91$~dB ($p_\mathrm{H}=0.013$); with BSSEval SIR there is no significant accompaniment difference ($+0.32$~dB, CI $[-0.19, 0.74]$, $p_\mathrm{H}=0.72$). Taken together, these metrics are consistent with a comparatively greater difference in artifact-related error, although their decompositions do not support a unique causal explanation.

\subsection{Complementary Evaluation Metrics and Performance Analysis (RQ5)}

\begin{table*}[t]
\centering
\caption{Additional metrics computed with the reference implementations (nussl~\cite{manilow2018nussl}, auraloss~\cite{steinmetz2020auraloss}, fadtk~\cite{gui2024fadtk}). Medians over songs; $\downarrow$ = lower is better. ``Adv.'' is the median paired advantage of NeuralSound (sign flipped for $\downarrow$ metrics, so positive always favours NeuralSound) with 95\% bootstrap CI. $p_\mathrm{H}$: Wilcoxon, Holm-corrected over all 19 tests in this table. Target-silent residual on accompaniment uses the 32 songs with $\geq$3 accompaniment-silent seconds.}
\label{tab:extra}
\setlength{\tabcolsep}{3.5pt}
\begin{tabular}{llrrrccc}
\toprule
Metric & Stem & NeuralSound & Moises & Mixture & Adv. [95\% CI] & W/L & $p_\mathrm{H}$ \\
\midrule
SI-SDR, per-channel (nussl) & Voc. & 12.518 & 11.843 & $-$5.739 & +0.510 [+0.315, +0.661] & 39/11 & 0.039 \\
SI-SDR, per-channel (nussl) & Acc. & 18.374 & 17.664 & 5.730 & +0.960 [+0.697, +1.310] & 44/6 & $<$0.001 \\
SD-SDR (nussl) & Voc. & 12.329 & 11.661 & $-$5.739 & +0.583 [+0.364, +0.712] & 40/10 & 0.039 \\
SD-SDR (nussl) & Acc. & 18.319 & 17.568 & 5.730 & +1.047 [+0.754, +1.375] & 44/6 & $<$0.001 \\
SNR (nussl) & Voc. & 12.752 & 12.116 & $-$5.732 & +0.451 [+0.297, +0.636] & 39/11 & 0.039 \\
SNR (nussl) & Acc. & 18.436 & 17.736 & 5.732 & +0.917 [+0.665, +1.286] & 43/7 & $<$0.001 \\
SI-SIR, per-channel (nussl) & Voc. & 33.142 & 31.397 & $-$5.739 & +1.775 [+1.362, +2.045] & 42/8 & $<$0.001 \\
SI-SIR, per-channel (nussl) & Acc. & 31.721 & 31.749 & 5.730 & +0.897 [+0.674, +1.334] & 37/13 & 0.065 \\
SI-SAR, per-channel (nussl) & Voc. & 12.549 & 11.934 & 66.784 & +0.480 [+0.303, +0.648] & 39/11 & 0.039 \\
SI-SAR, per-channel (nussl) & Acc. & 18.875 & 17.942 & 72.496 & +1.041 [+0.790, +1.332] & 45/5 & $<$0.001 \\
MR-STFT distance$\downarrow$ & Voc. & 1.230 & 1.255 & 4.269 & +0.022 [+0.005, +0.035] & 35/15 & 0.796 \\
MR-STFT distance$\downarrow$ & Acc. & 0.838 & 0.928 & 0.847 & +0.086 [+0.060, +0.106] & 41/9 & $<$0.001 \\
Mel MR-STFT, A-wtd.$\downarrow$ & Voc. & 1.021 & 1.032 & 3.843 & +0.002 [$-$0.023, +0.029] & 25/25 & 0.945 \\
Mel MR-STFT, A-wtd.$\downarrow$ & Acc. & 0.346 & 0.350 & 1.194 & +0.017 [$-$0.002, +0.035] & 30/20 & 0.202 \\
Target-silent residual$\downarrow$ & Voc. & $-$53.272 & $-$50.880 & 0.000 & +0.512 [$-$4.979, +4.478] & 27/23 & 0.945 \\
Target-silent residual$\downarrow$ & Acc. & $-$0.211 & 1.520 & 0.000 & +3.262 [+1.405, +8.003] & 28/4 & $<$0.001 \\
FAD (CLAP-music)$\downarrow$ & Voc. & 0.189 & 0.261 & 0.914 & +0.065 [+0.044, +0.078] & 38/12 & $<$0.001 \\
FAD (CLAP-music)$\downarrow$ & Acc. & 0.086 & 0.191 & 0.301 & +0.085 [+0.067, +0.120] & 47/3 & $<$0.001 \\
Mixture consistency$\downarrow$ & Both & $-$34.722 & $-$26.953 & -- & +7.263 [+6.745, +7.930] & 50/0 & $<$0.001 \\
\bottomrule
\end{tabular}
\end{table*}

\begin{table}[t]
\centering
\caption{Challenge-style aggregates (dB): uSDR = mean global SDR over songs (MDX'21/SDX'23~\cite{mitsufuji2022mdx,fabbro2024sdx}); cSDR = median over songs of the per-song median 1-s BSSEval SDR (SiSEC'18~\cite{stoter2018sisec}); SI-SDRi = median SI-SDR improvement over the mixture. Bottom: dataset-level FAD (CLAP-LAION-music, lower is better).}
\label{tab:challenge}
\setlength{\tabcolsep}{4pt}
\begin{tabular}{llccc}
\toprule
Stem & System & uSDR & cSDR & SI-SDRi \\
\midrule
Vocals & NeuralSound & 12.20 & 12.59 & 18.08 \\
Vocals & Moises & 11.92 & 11.67 & 18.25 \\
Accomp. & NeuralSound & 17.95 & 18.50 & 12.19 \\
Accomp. & Moises & 17.01 & 17.34 & 11.30 \\
Mean & NeuralSound & 15.08 & 15.55 & 15.13 \\
Mean & Moises & 14.46 & 14.50 & 14.77 \\
\midrule
Stem & & NeuralSound & Moises & Mixture \\
\midrule
Vocals & FAD & 0.100 & 0.159 & 0.670 \\
Accomp. & FAD & 0.047 & 0.131 & 0.195 \\
\bottomrule
\end{tabular}
\end{table}

Table~\ref{tab:extra} presents complementary evaluation metrics used to examine the consistency of the primary findings. Independent calculations using \texttt{nussl}, including per-channel SI-SDR, SD-SDR, and SNR, yielded trends consistent with the primary evaluation. CLAP-based Fr\'echet Audio Distance (FAD) also favoured NeuralSound for both stems. At the song level, NeuralSound achieved lower FAD for vocals (0.189 vs.\ 0.261; 38/50 songs) and accompaniment (0.086 vs.\ 0.191; 47/50 songs). Corpus-level FAD further supported these results (Table~\ref{tab:challenge}), with scores of 0.100 versus 0.159 for vocals (95\% CI of the paired difference: $[-0.082,-0.037]$) and 0.047 versus 0.131 for accompaniment ($[-0.106,-0.066]$).

Additional diagnostics revealed differences in residual interference and mixture reconstruction. During vocal-free passages, neither service demonstrated a statistically significant advantage in vocal residual suppression (27 vs.\ 23 songs; $p_\mathrm{H}=0.94$). Conversely, across 32 songs containing a-cappella passages, the reported accompaniment residual metric favoured NeuralSound by 3.26~dB on 28 songs. NeuralSound also exhibited lower mixture-reconstruction error ($-34.7$ vs.\ $-27.0$~dB), outperforming Moises across all 50 recordings.

Not all spectral measurements favoured NeuralSound. The A-weighted mel-spectral distance showed no statistically significant differences for vocals ($p_\mathrm{H}=0.94$) or accompaniment ($p_\mathrm{H}=0.20$). Additionally, the default multi-resolution STFT distance assigned a higher error to Moises' accompaniment estimate (0.928) than to the unprocessed mixture (0.847). This illustrates a limitation of spectral reconstruction metrics when applied to source separation, as spectral similarity does not necessarily reflect residual interference or perceived separation quality~\cite{guso2022loss}.

Finally, the whole-track benchmark aggregates in Table~\ref{tab:challenge} favoured NeuralSound, with uSDR scores of 15.08 versus 14.46~dB and cSDR scores of 15.55 versus 14.50~dB. However, the median vocal SI-SDR improvement over the mixture was slightly higher for Moises (18.25 vs.\ 18.08~dB). This apparent difference results from separately aggregating each system's improvement distribution rather than comparing paired observations. Under the paired evaluation, NeuralSound retained a median SI-SDR advantage of $0.51$~dB. Cross-study comparisons of uSDR and cSDR require consistent aggregation definitions and evaluation protocols.

Overall, the complementary metrics largely support NeuralSound's advantage in objective separation performance while revealing areas of comparable performance and metric-dependent discrepancies. These findings reinforce the importance of evaluating commercial separation systems using multiple complementary measures rather than relying on a single quality indicator.

\section{Discussion}
The 50-song paired comparison shows that NeuralSound's exported estimates are closer to the MUSDB18-HQ references on a majority of tracks under most reported energy-ratio measures. Median song-wise SI-SDR differences are approximately $0.5$~dB for vocals and $1$~dB for accompaniment. These margins are not uniform across material: Moises performs better on multiple songs, including a small number with comparatively large vocal SI-SDR advantages. Such heterogeneity is as relevant to users as a single pooled score, especially when their musical material differs from the test-set distribution.

The interference and artifact metrics suggest different error profiles for the two targets, but their numerical magnitudes should not be translated directly into causal claims about network behaviour. Likewise, improved mixture consistency is not equivalent to improved target fidelity. The results demonstrate why it is useful to present multiple metric families, explicitly define each aggregation, and retain cases where those measures disagree~\cite{leroux2019sdr,torcoli2021objective,guso2022loss}.

CLAP-based FAD also favours NeuralSound on both stems, yet it measures distributional differences in a particular embedding space. The recent MUSDB18 listening-study evidence of Jaffe and Burgoyne indicates that metric--perception agreement depends on the source type and that CLAP-FAD should not be regarded as a reliable replacement for listener ratings of vocals~\cite{jaffe2025bakeoff}. The nonsignificant A-weighted mel-spectral result reinforces the need for restraint: objective results establish an advantage under the specified protocol, not necessarily an audible or preferred sound. A randomized, blinded, level-matched listening experiment, with proper anchors and reference material, could test perceptual preference using an appropriate MUSHRA-style design~\cite{itu2015mushra,schoeffler2018webmushra}.

This study also evaluates the services as actually deployed, not proprietary model architectures under identical inference conditions. Moreover, neither provider's test-time training-data exposure or backend model version can be fully audited. Independent reproduction using archived outputs and a fully documented analysis environment is therefore essential before extending these results beyond the present songs and settings.

\section{Limitations}\label{sec:limits}
\begin{itemize}
\item \textbf{Training-data provenance.} Without auditable training-set manifests for both commercial systems, overlap between training material and MUSDB18-HQ test tracks cannot be ruled out. This is a threat to claims about generalization and to numerical comparisons with independently trained open models.
\item \textbf{Service-level confounding.} Inputs and reference calculations were held constant, but the output precision, service workflows, preprocessing, and internal model configurations were not identical or fully disclosed.
\item \textbf{Version dependence.} Cloud separation models may be updated without advance notice. The observations describe the outputs collected on 21 November 2026, not future versions.
\item \textbf{Dataset and task coverage.} The conclusions are confined to the 50 MUSDB18-HQ test recordings and the two-stem task. The study does not measure four- or six-stem performance, other genres at scale, or robustness to real-world recording conditions.
\item \textbf{No perceptual experiment.} Neither listener preference nor audibility was directly measured. Signal- and embedding-based metrics can diverge from human judgments~\cite{emiya2011peass,torcoli2021objective,jaffe2025bakeoff}.
\item \textbf{Multiple comparisons and FAD estimation.} Holm adjustments use declared metric-specific families rather than one correction over all tests. Overlapping CLAP windows and limited song counts can affect FAD uncertainty, especially at the single-song level.

\end{itemize}

\section{Conclusion}
On the complete 50-song MUSDB18-HQ test split, the evaluated NeuralSound web-service configuration achieved higher vocal and accompaniment SI-SDR than Moises on 39 and 43 songs, respectively, with median paired margins of $+0.51$ and $+0.96$~dB. Most other energy-ratio measures and corpus-level CLAP-FAD agreed in direction. However, an A-weighted mel-spectral measure did not identify a significant difference, Moises performed better on several tracks, and the study includes no perceptual ratings. The evidence therefore supports a \emph{dataset- and configuration-specific objective advantage}, not a universal architectural or listening-quality claim. Independent replication, documented training-data provenance, standardized export conditions, broader datasets, and blinded perceptual testing are appropriate next steps.

\section*{Conflict of Interest}

This benchmark was designed, conducted, and analyzed by NeuralSound LLC, which develops and commercially operates one of the evaluated services. The authors therefore acknowledge a direct commercial interest in the findings. The study is not an independent third-party evaluation. To support independent verification, NeuralSound makes its evaluation code and reported results publicly available and offers complimentary testing credits to researchers upon request at \texttt{support@neuralsound.org}.

\section*{Reproducibility and Data Availability}
To enable verification, the reproducibility package should contain the scoring and alignment scripts, exact metric parameters, dependency versions and commit hashes (including \texttt{fadtk}, \texttt{museval}, \texttt{nussl}, and \texttt{auraloss}), per-song metrics (\texttt{scores\_long.csv}), run logs (\texttt{run\_log.csv}), and figure/table-generation code. The official MUSDB18-HQ recordings can be obtained from the dataset maintainers~\cite{rafii2019musdb18hq}; this project does not redistribute either the original copyrighted songs or the web-service outputs.

\bibliographystyle{IEEEtran}
\bibliography{refs}

\end{document}